\documentclass[10pt,conference,letterpaper]{IEEEtran}
\IEEEoverridecommandlockouts
\ifCLASSINFOpdf
\else
  \usepackage[dvips]{graphicx}
\fi
\usepackage{amsmath}
\usepackage{amsthm}
\usepackage{amssymb}
\usepackage{dsfont}
\usepackage[ruled,vlined]{algorithm2e}
\newtheorem{lemma}{Lemma}
\newtheorem{theorem}{Theorem}
\usepackage{xfrac}
\usepackage{xcolor}
\usepackage{enumitem}

\usepackage{array}
\begin{document}
%
\title{ELIAS: Efficient LLM Inference via Adaptive Speculative Decoding in the Collaborative Edge-Cloud Continuum}

\author{
\IEEEauthorblockN{
Songyuan Li\IEEEauthorrefmark{2}\IEEEauthorrefmark{1}\thanks{* Corresponding author. Work done primarily while the author was with Queen Mary University of London, UK.},
Ahmed M. Abdelmoniem\IEEEauthorrefmark{3}
}
\IEEEauthorblockA{
\IEEEauthorrefmark{2}\textit{Department of Software Engineering and Cybersecurity, Aston University}, Birmingham, U.K.
}
\IEEEauthorblockA{
\IEEEauthorrefmark{3}\textit{School of Electronic Engineering and Computer Science, Queen Mary University of London}, U.K.
}
\IEEEauthorblockA{
s.li71@aston.ac.uk, ahmed.sayed@qmul.ac.uk
}
}

\markboth{Journal of \LaTeX\ Class Files,~Vol.~14, No.~8, August~2015}%
{Shell \MakeLowercase{\textit{et al.}}: Bare Demo of IEEEtran.cls for IEEE Transactions on Magnetics Journals}
%



\IEEEtitleabstractindextext{%
\begin{abstract}
Nowadays, LLMs are transforming smart mobile applications but demand high-quality, efficient responses. Edge computing is a solution, yet existing methods (model compression, distributed partitioned LLM inference) often compromise either response quality or efficiency. To this end, we reposition speculative decoding for robust and efficient LLM inference at the collaborative edge-cloud continuum. A lightweight edge-based draft LLM generates candidate tokens, which a powerful cloud-based target LLM batch-verifies to preserve cloud LLM-level output quality. However, naively deploying speculative decoding at edge-cloud falls short in: (1) suboptimal edge draft LLM configurations can waste local computations and slow candidate token generation, impairing end-to-end speculative decoding throughput; (2) it is non-trivial to sustain high-performance speculative decoding in dynamic edge-cloud environments. Therefore, we propose ELIAS (\underline{E}fficient \underline{L}LM \underline{I}nference via \underline{A}daptive \underline{S}peculative Decoding) in collaborative edge-cloud. ELIAS learns the user-query pattern and the speculative decoding behavior on heterogeneous edge devices, based on which edge draft LLM deployment decisions are made by solving a per-edge optimization problem. Furthermore, ELIAS includes a distributed, workload-aware mechanism to tune the edge speculative decoding length at runtime with theoretically-provable close-to-optimal performance guarantees. Experimental results demonstrate that ELIAS improves speculative edge-cloud decoding throughput, reaching 1.48x speedup in different situations over key baselines.
\end{abstract}

}

\maketitle

\IEEEdisplaynontitleabstractindextext

%
\IEEEpeerreviewmaketitle

\section{Introduction}
We have been witnessing rapid advancements in large language models (LLMs), which exhibit strong capabilities in natural language understanding \cite{Chowdhery2023PaLM}, text generation \cite{Touvron2023LLaMA}, and complex reasoning \cite{Yao2023Tree}, enabling applications such as conversational agents and content creation. However, as LLM applications increasingly move toward the network edge to enhance real-time user interaction \cite{Qu2025Mobile, Tian2025CLONE}, deploying state-of-the-art LLMs on resource-constrained edge devices remains challenging due to their substantial computational and memory demands. Model compression techniques (e.g., quantization \cite{Hu2025QLLMS, Zhang2024Edge}, pruning \cite{Zhao2025HAPE, Ma2023LLM}, and distillation \cite{Kundu2024Efficiently}) reduce inference cost but may degrade model quality. Distributed inference \cite{Zhang2025EdgeShard, Younesi2026Splitwise} partitions LLM computation across edge and cloud but introduces communication overhead and struggles with device heterogeneity. Remote inference \cite{Hou2026Game, Fang2023LLMs} offloads LLM inference computation entirely to the cloud, sacrificing the latency and privacy benefits that motivate edge deployment in the first place.

Recently, speculative decoding \cite{Yaniv2023Fast} has emerged as a promising technique for accelerating LLM inference. It uses a lightweight faster draft LLM to generate a sequence of candidate tokens, which are then batch-verified in a single forward pass by a larger, more accurate target LLM to preserve output quality. Since standard auto-regressive decoding produces only one token per forward pass, verifying multiple candidate tokens in a single pass significantly improves inference throughput. In this work, we extend speculative decoding to the collaborative edge-cloud continuum. Specifically, we consider a system consisting of a shared cloud server hosting a large target model and multiple heterogeneous edge devices, each running a lightweight draft model scaled to its computational and memory constraints. The edge devices generate candidate tokens locally, while the cloud server batches and verifies them, leveraging the complementary strengths of the edge and cloud tiers to enable efficient, high-quality LLM inference.

Despite its promise, the naive deployment of speculative decoding over the edge-cloud continuum raises system-level challenges that must be addressed to enable consistently robust and efficient LLM inference in real-world settings. These challenges are driven by pronounced heterogeneity in edge-device resource capacities, fluctuating network conditions, and dynamically varying user query arrival rates, which impede the full realization of speculative decoding’s potential. Specifically, we focus on two key challenges:

\textit{1. Heterogeneity-aware Edge Draft Model Selection:} It is non-trivial to select an appropriately sized and architected draft LLM for each edge device. Edge devices vary widely in memory capacity, computational capability, and user query (or task) characteristics. The selection of the draft LLM must balance candidate token quality on local query tasks against operational efficiency. For example, a larger draft LLM produces higher-quality candidate tokens that are better aligned with those of the target LLM, yet its higher edge-side computational cost and slower drafting speed can ultimately degrade end-to-end collaborative edge-cloud speculative decoding throughput. We find in Sec.~\ref{subsubsec:non_optimal_edge_deployment} that a suboptimal edge draft model deployment leads to up to 2.7x LLM speculative decoding performance degradation.

\begin{figure*}[t]
    \centering
    \includegraphics[width=\textwidth]{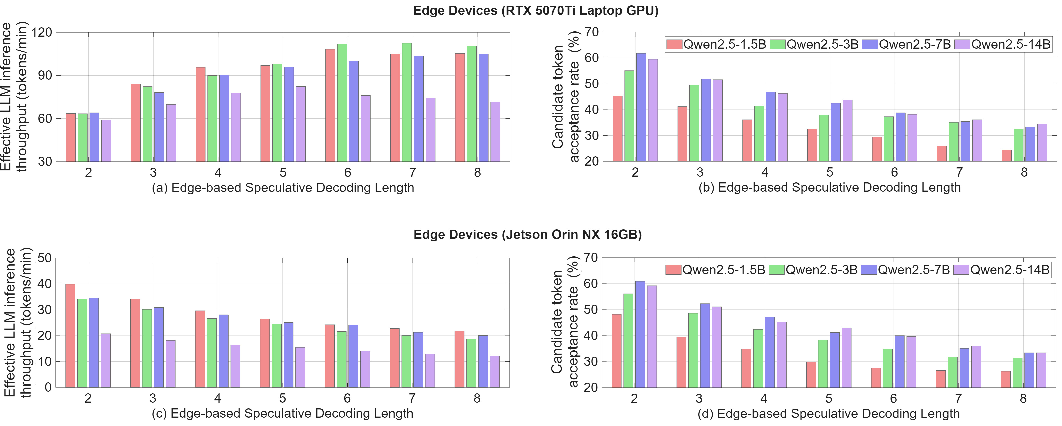}
    \vspace{-2em}
    \caption{Impact of edge-based draft LLM deployment and speculative decoding length adaptation on SQuAD 1.1 QA tasks.}
    \label{fig:motivation_deployment}
    \vspace{-1em}
\end{figure*}

\textit{2. Adaptive Speculative Decoding Length Control under Dynamic Conditions:} The optimal speculative decoding length (i.e., the number of candidate tokens generated per speculative decoding round) depends on multiple interacting factors and must be adapted online to the current system state, including the dynamic pending verification load at the cloud and the edge-side query arrival dynamics. For example, a longer speculative decoding length increases effective LLM inference progress per round but also raises communication costs and the cloud verification workload, thereby increasing the risk of congestion in the shared cloud's token verification queue. In Sec.~\ref{subsubsec:non_optimal_decoding_length}, we observe that an inappropriate speculative decoding length can lead to up to 3.5x performance degradation in LLM speculative decoding. Motivated by these challenges, we aim to answer the following
research questions:
\begin{itemize}[leftmargin=32pt]
\item[(RQ1)] \textit{How should draft models be deployed across heterogeneous edge devices to maximize speculative decoding throughput given each device's local query task and resource constraints?}
\item[(RQ2)] \textit{How can each edge device dynamically adapt its speculative decoding length under fluctuating network conditions, cloud token verification load, and local user query arrival rates?}
\end{itemize}

In this paper, we propose ELIAS (\underline{E}fficient \underline{L}LM \underline{I}nference via \underline{A}daptive \underline{S}peculative Decoding), a two-level optimization framework for collaborative edge-cloud speculative decoding. ELIAS contains two components. \textit{First,} to address the edge draft model deployment (RQ1), ELIAS employs a lightweight transformer-based acceptance predictor to learn local user-query task characteristics and estimate the speculative decoding acceptance probabilities of candidate draft LLMs on heterogeneous edge devices. Edge draft LLM deployment decisions are made by solving a per-edge optimization problem. \textit{Second,} to address the runtime edge speculative decoding length adaptation (RQ2), ELIAS designs a distributed, workload-aware mechanism based on Lyapunov optimization to dynamically tune the edge-based speculative decoding length, sustaining efficient LLM inference serving over long-term operation. Our main contributions are as follows:
\begin{itemize}[leftmargin=*]
\item We provide a comprehensive analysis of the key factors driving performance degradation in collaborative edge-cloud speculative decoding for efficient LLM inference, focusing on the edge-based draft model deployment and runtime speculative length adaptation.
\item We design ELIAS with theoretically provable close-to-optimal performance guarantees on long-term effective LLM inference throughput, while requiring no prior knowledge of user query arrival distributions and adapting online to time-varying edge-cloud workloads.
\item We conduct extensive experiments on a simulated heterogeneous edge-cloud testbed with diverse edge devices, network conditions, and query workloads. Experimental results demonstrate that ELIAS consistently achieves up to 1.48x speedup in effective LLM inference throughput over state-of-the-art baselines, while maintaining robust performance under varying network bandwidths, propagation delays, and user query arrival rates.
\end{itemize}

\section{Background and Motivation}
\subsection{Heterogeneity in Edge Environments}
Collaborative edge--cloud intelligence integrates heterogeneous edge-AI devices with powerful cloud-based LLM infrastructure to deliver robust, high-quality LLM inference services. However, the inherent diversity and uncertainty of real-world edge environments pose significant challenges, which we characterize along the following two key dimensions.

\textbf{1) Heterogeneous edge device capabilities:} Edge devices span a wide spectrum of computational resources, from embedded AIoT platforms (e.g., NVIDIA Jetson Orin NX) and smartphones (e.g., iPhone and Android mobile devices) to AI-capable personal computers (e.g., NVIDIA GeForce RTX GPU-enabled desktops and laptops). The resulting performance disparity is substantial. For instance, the NVIDIA Jetson Orin NX delivers approximately 3.76 TFLOPS in BF16, whereas a laptop equipped with an RTX 5070Ti Laptop GPU offers 26.1 TFLOPS, representing a 6.94x difference in floating-point throughput available for on-device LLM inference.

\textbf{2) Diverse edge task characteristics:} LLM-based applications running on edge devices exhibit considerable variation in the complexity of incoming user queries, the dynamics of user query arrival rates, and the supported LLM model family architectures. These differences directly affect the feasibility and effectiveness of on-device deployment of draft LLMs.

Together, these factors make the deployment of well-matched draft LLMs at the edge non-trivial, as it must account for both the heterogeneous computational capabilities of edge devices and the varying task characteristics of user queries. Moreover, dynamic runtime factors, such as fluctuating query arrival rates and changing speculative decoding workloads, can introduce transient mismatches with established operational configurations, leading to performance degradation over time.

\begin{figure}[t]
    \centering
    \includegraphics[width=0.775\columnwidth]{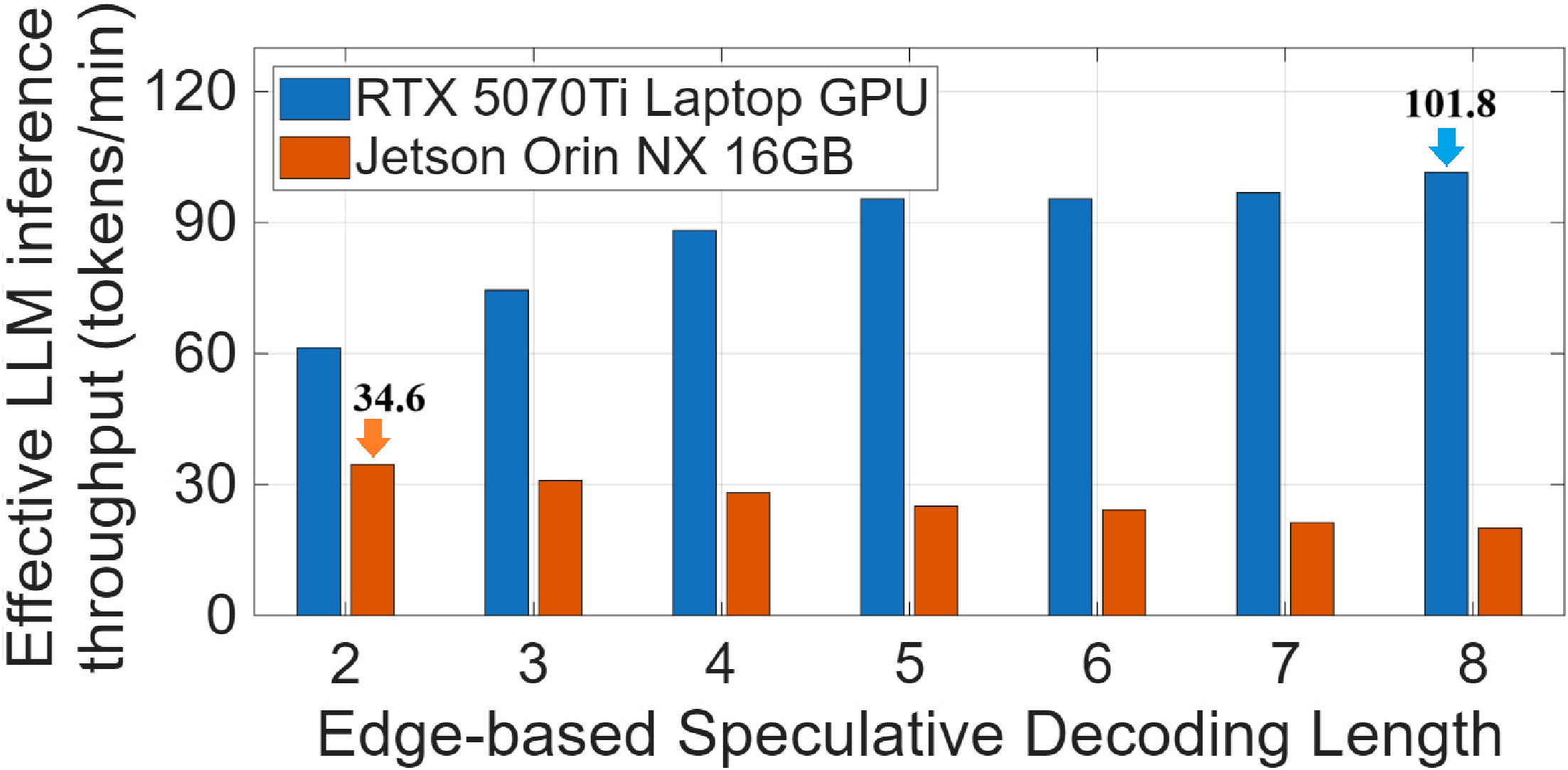}
    \vspace{-0.25em}
    \caption{Impact of edge device heterogeneity on the optimal speculative decoding length.}
    \label{fig:motivation_heterogeneity}
    \vspace{-0.85em}
\end{figure}

\begin{figure}[t]
    \centering
    \includegraphics[width=0.775\columnwidth]{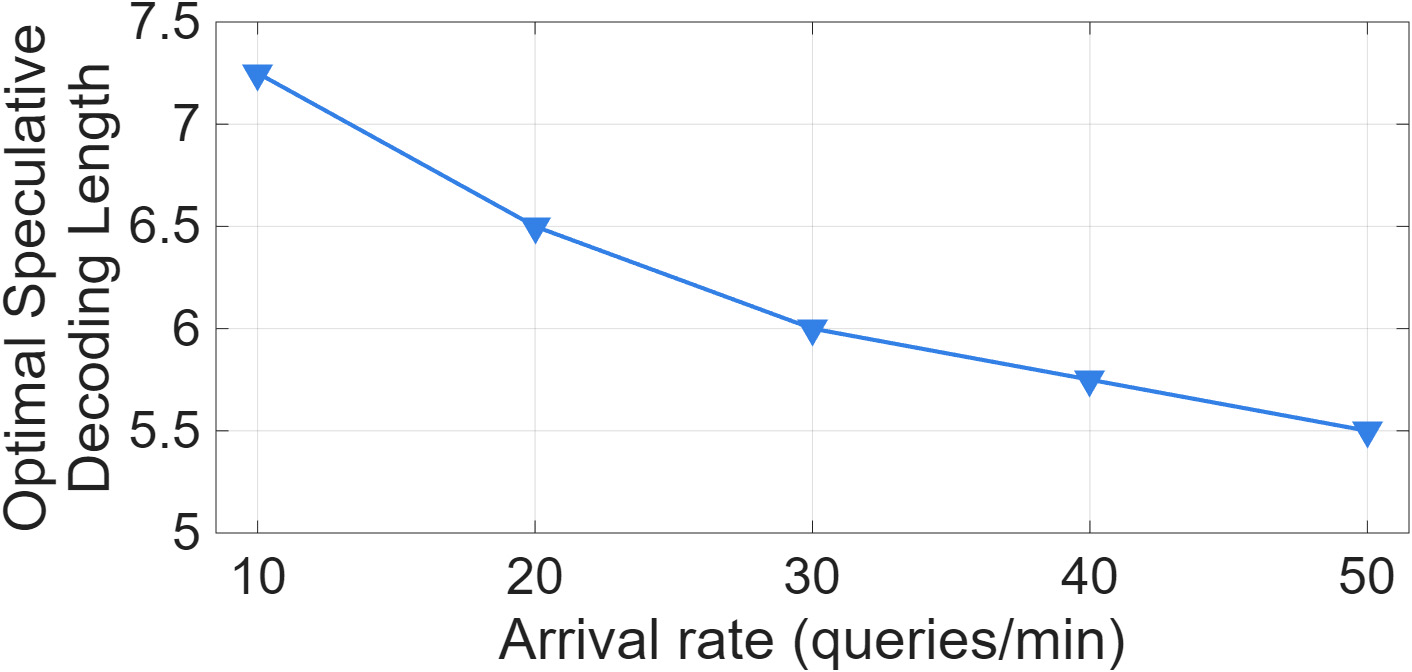}
    \vspace{-0.25em}
    \caption{Impact of user query arrival rate on the optimal speculative decoding length.}
    \label{fig:motivation_arrival}
    \vspace{-1.3em}
\end{figure}

\subsection{Speculative Decoding in the Edge}\label{subsec:motivation_experiments}

To analyze the performance of speculative edge-cloud decoding, we set up a simulation testbed comprising heterogeneous edge devices (RTX 5070 Ti Laptop GPU and Jetson Orin NX 16GB) collaborating with a shared cloud server hosting Qwen2.5-32B-Instruct as the target LLM. Four candidate draft LLMs (Qwen2.5-1.5B/3B/7B/14B-Instruct) are evaluated across varying speculative decoding lengths on SQuAD 1.1 question-answering (QA) tasks. The results shown in Fig.~\ref{fig:motivation_deployment}, Fig.~\ref{fig:motivation_heterogeneity}, and Fig.~\ref{fig:motivation_arrival} support the following observations.

\subsubsection{Non-optimal edge draft LLM deployment degrades performance:}
\label{subsubsec:non_optimal_edge_deployment}
As shown in Fig.~\ref{fig:motivation_deployment}(a) and Fig.~\ref{fig:motivation_deployment}(c), effective inference throughput depends strongly on the deployed edge draft LLM. Qwen2.5-3B achieves the highest throughput on the RTX 5070 Ti Laptop GPU, reaching approximately 115 tokens/min at $K\!=\!6$, whereas Qwen2.5-1.5B performs best on the more resource-constrained Jetson Orin NX 16GB, reaching approximately 40 tokens/min at $K\!=\!2$. Larger draft models do not necessarily perform better. Although they generally provide higher candidate-token acceptance rates, as shown in Fig.~\ref{fig:motivation_deployment}(b) and Fig.~\ref{fig:motivation_deployment}(d), their slower edge-side generation increases the duration of each speculative decoding round. For example, deploying Qwen2.5-14B instead of Qwen2.5-1.5B on the Jetson Orin NX reduces throughput by approximately 2.7$\times$. These results motivate heterogeneity-aware draft LLM deployment that balances candidate quality and edge-side generation efficiency.

\subsubsection{Non-optimal edge-based speculative decoding length degrades performance:}
\label{subsubsec:non_optimal_decoding_length}
The speculative decoding length $K$ also has a substantial impact on inference throughput. On the RTX 5070 Ti Laptop GPU, the throughput of Qwen2.5-3B increases from approximately 85 tokens/min at $K!=!2$ to 115 tokens/min at $K!=!6$, before declining at larger values. Selecting an inappropriate $K$ can therefore cause up to 1.4$\times$ throughput degradation even when the optimal draft model is deployed. Moreover, the optimal $K$ varies across devices and workload conditions. As shown in Fig.~\ref{fig:motivation_heterogeneity}, the RTX 5070 Ti Laptop GPU performs best at $K!=!8$, whereas the Jetson Orin NX 16GB performs best at $K!=!2$ and experiences decreasing throughput as $K$ increases. Fig.~\ref{fig:motivation_arrival} further shows that the optimal $K$ decreases from approximately 7.3 to 5.5 as the query arrival rate rises from 10 to 50 queries/min, helping alleviate cloud-side verification congestion. These observations motivate runtime adaptation of $K$ to device heterogeneity, query arrivals, and system workload.

\section{Efficient LLM Inference Scheme based on Speculative Edge-Cloud Decoding}
To achieve consistently efficient LLM inference serving at the edge, we propose ELIAS, an \underline{E}fficient \underline{L}LM \underline{I}nference Serving method based on \underline{A}daptive \underline{S}peculative Decoding for the Collaborative Edge-Cloud Continuum. ELIAS aims to enhance the long-term average verified token throughput of LLM inference serving systems. 

\begin{figure}[t]
    \centering
    \includegraphics[width=\columnwidth]{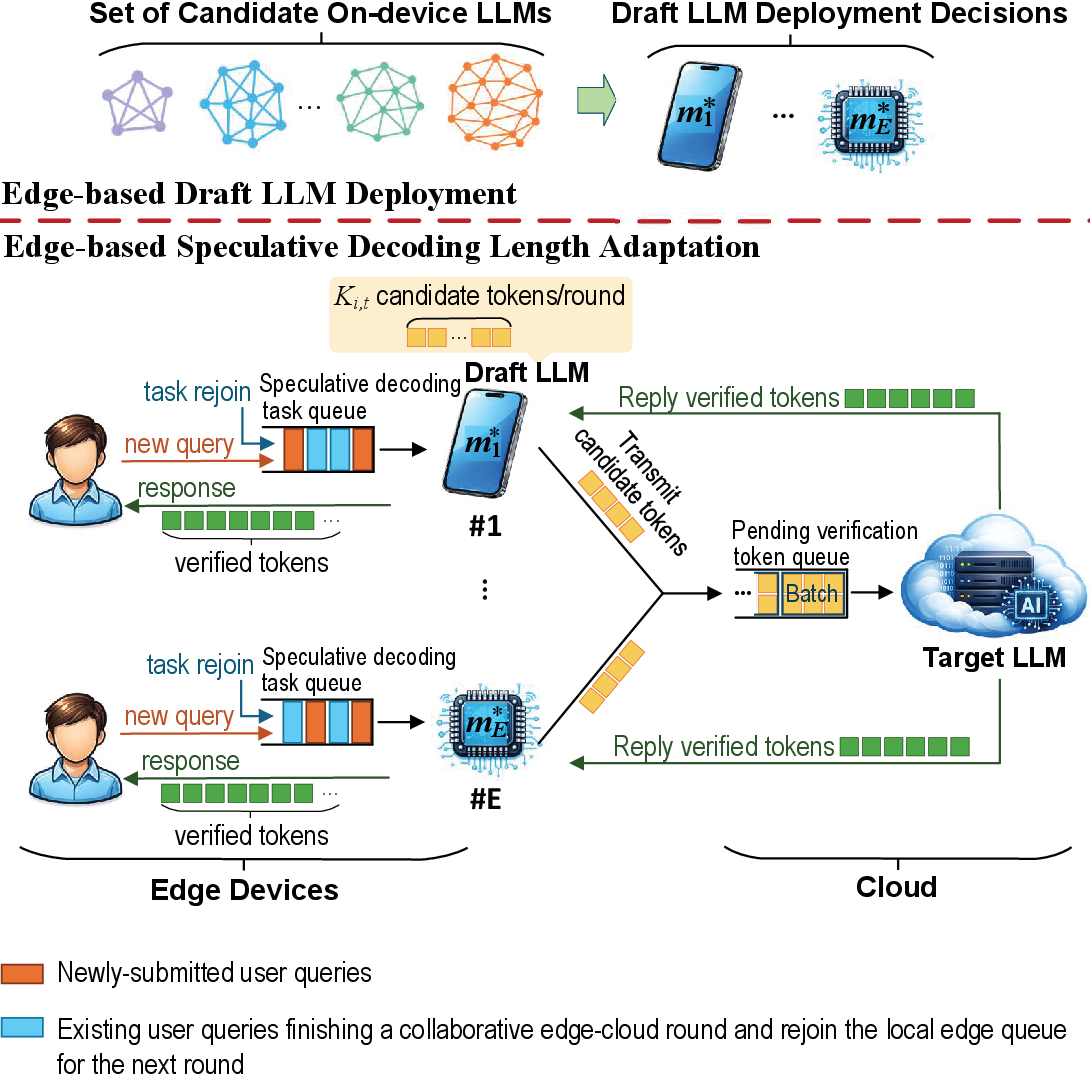}
    \vspace{-2em}
    \caption{Overview of ELIAS which contains two major components: (1) Edge-based draft LLM selection and deployment, and (2) Workload-aware edge-based speculative decoding length adaptation during runtime.}
    \label{fig:system_model}
    \vspace{-1.25em}
\end{figure}

\subsection{Overview of ELIAS}
\noindent As shown in Fig. \ref{fig:system_model} , ELIAS contains two major components:

\textbf{1) Edge-based Draft LLM Deployment:} In Fig. \ref{fig:system_model} (upper), each edge device independently runs ELIAS's model selection algorithm to identify the best-fit on-device LLM from a set of candidates, deploying it locally as the draft model for collaborative edge-cloud speculative decoding. This distributed selection process ensures that the architecture and size of each chosen draft model balance candidate token quality against operational efficiency under the respective device's resource constraints.

\textbf{2) Edge-based Speculative Decoding Length Adaptation:} In Fig.~\ref{fig:system_model} (lower), ELIAS adaptively tunes the speculative decoding length at each edge device during runtime, i.e., the number of candidate tokens generated per decoding round. It regulates the pending verification workload at the shared cloud target LLM server and ensures operational efficiency across the multi-edge speculative decoding scenario.

\subsection{Speculative Edge-Cloud Decoding Design}
\subsubsection{Edge-cloud computing model} We consider an edge-cloud computing system that supports collaborative speculative decoding for LLM inference. The system comprises a set of heterogeneous edge devices, denoted by $\mathcal{E}=\{1,...,E\}$, and a remote cloud server, as illustrated in Fig.\ref{fig:system_model} (lower). Let $B_i$ and $L_i$ indicate the network bandwidth and latency between the edge device $i$ and the cloud. For analytical tractability, we divide time into discrete timeslots, indexed by $t=\{1,2,3,...\}$, with each slot having duration $\tau$. 

\subsubsection{Speculative decoding task model} For each edge device $i$, an on-device draft LLM $m$ is selected from a candidate set $\mathcal{M}_i$ for deployment under local hardware resource constraints. Here, $\mathcal{M}_i$ is the set of feasible draft LLMs whose runtime memory demand does not exceed the memory budget of edge device $i$. The selected edge-based draft LLM $m$ directly serves user QA queries $u_i$, where $P_i$ denotes the input prompt length in tokens. During each speculative edge-cloud decoding round $r_i=\{1,2\dots\}$, the edge draft LLM $m$ auto-regressively generates a speculative token sequence $\mathbf{x}_i=\left(x_1,x_2,...x_{K}\right)$ at low latency. The candidate token generation rate of edge device $i$ when running the edge draft LLM $m$ is denoted by $\mu_{i,m}$.

These speculative candidate tokens $\mathbf{x}_i$ are then transmitted to the cloud. In the first speculative edge-cloud decoding round ($r_i=1$), the input prompt tokens are also transmitted to synchronously initialize the QA context in the cloud for subsequent candidate token verification. The cloud-based target LLM $m_c$, which is typically more powerful, batch-verifies these edge-generated candidate tokens in a single batched forward pass by leveraging the causal self-attention masking property of transformer-based LLMs \cite{Yaniv2023Fast, Chen2023Accelerating}. The service rate of batched token verification by cloud-based target LLM $m_c$ is $\mu_c$.

A candidate token $x_j$ is accepted if it matches what the target model $m_c$ would have produced at the same position. The verification process retains the longest prefix of consecutive accepted candidate tokens:
\begin{itemize}[leftmargin=*]
\item If all candidate tokens in $\mathbf{x}_i$ pass the target LLM $m_c$'s token verification, the entire sequence $\mathbf{x}_i$ is preserved. 
\item Otherwise, let $x_j$ be the first token rejected by $m_c$. The target LLM $m_c$ then falls back to standard auto-regressive decoding starting from position $j$ and produces a corrected token $x_j^{c}$. The resulting verified token sequence is $(x_1,x_2,\dots,x_j^{c})$. The verified token sequence $(x_1,x_2,\dots,x_j^{c})$ is returned to the edge device $i$, which appends it to the existing QA context. 
\end{itemize}
The draft LLM $m$ then initiates the next round of speculative decoding. This collaborative edge-cloud process continues until the verified sequence produces a special end-of-sequence token (e.g. $ \langle\text{eos}\rangle $), indicating termination of the current QA response.

\subsection{Edge Draft LLM Deployment}\label{subsec:edge_draft_llm_deployment}
\subsubsection{Edge-cloud computation and communication costs analysis}
Assuming the edge-based draft LLM $m$ is deployed on the edge device $i$, the edge computation time would consist of the auto-regressive candidate token generation with speculative decoding length $K$, which is formulated by $\Gamma_{i}^{\textup{e}}(m,K)= K/\mu_{i,m}$, where $(m, K)$ represents the edge-based draft LLM configuration influencing the time efficiency of speculative edge-cloud decoding. Similarly, the cloud computation time consists of the time required to batch-verify $K$ edge-generated candidate tokens, which is formulated as $\Gamma^{\textup{c}}=1/\mu_c$.

Let $\sfrac{d}{B_i}$ represent the per-token transmission delay between the edge and cloud, where $d$ is the bit size per token. The communication time between the edge and the cloud during a speculative decoding round includes the time required to upload edge-generated candidate tokens and return cloud-verified tokens. In the first speculative decoding round ($r_i=1$), edge-to-cloud transmission incurs an additional one-time delay of $\sfrac{L_i\cdot d}{B_i}$ to upload the initial prompt tokens:
\begin{equation}
\textstyle\Gamma_i^{\textup{net}}(m,K)=\frac{d}{B_i}\cdot\left(K+P_i \cdot \mathds{I}_{\left\{r_i=1\right\}}+\sum\limits_{k=0}^{K-1}(\alpha_{i, m})^k\right)+ 2 L_i,
\end{equation}
where $\mathds{I}_{\{\cdot\}}$ is an indicator function. Note that $\alpha_{i,m}$ is the acceptance probability of edge-generated candidate tokens during cloud-side verification. Its estimation is provided later in Sec.~\ref{subsubsec:speculative_decoding_acceptance_estimation}. To summarize, the total time cost including edge-cloud computation and communication within a speculative decoding round can be $\Gamma_i^{\textup{tot}}(m,K) = \Gamma_{i}^{\textup{e}} + \Gamma^{\textup{c}} + \Gamma_i^{\textup{net}}$.

\subsubsection{Draft LLM deployment decision for each edge device}
In ELIAS, we define the decision variable $\psi_{i,m}\in\{0,1\}$, where $\psi_{i,m}\!=\!1$ indicates that the edge draft LLM $m\in\mathcal{M}_i$ is deployed on the edge device $i$ and $\psi_{i,m}\!=\!0$ otherwise. Exactly one candidate draft LLM is selected for deployment on edge device $i$, i.e., $\sum\nolimits_{m\in\mathcal{M}_i}\psi_{i,m}=1$. 

Given $\psi_{i,m}\!=\!1$, the effective LLM inference progress $G_i(m,K)$ in a speculative edge-cloud decoding round is measured by the expected number of tokens appended to the QA context. It comprises the accepted prefix of edge-generated candidate tokens together with the corrected token emitted by the target LLM whenever a rejection occurs, formulated by $G_i(m,K)=\sum_{k=0}^{K-1}(\alpha_{i,m})^k$. Accordingly, the effective LLM inference throughput is defined as:
\begin{equation}
R_i(m,K)=G_i(m,K)/\Gamma_i^{\textup{tot}}(m,K).
\end{equation}
Therefore, the objective of ELIAS's edge draft LLM deployment is maximizing $R_i(m,K)$, which can be described as the following optimization problem \texttt{P1}:
\begin{equation}\nonumber
\begin{aligned}
\texttt{(P1):} &\textstyle\max \sum_{m \in \mathcal{M}_i} \sum\nolimits_{K=K_i^{\text{min}}}^{K_i^{\text{max}}} \mathbb{E}\left[\psi_{i, m}\cdot R_i(m,K)\right] \\
& \textstyle \text{s.t.} \sum\limits_{m \in \mathcal{M}_i} \psi_{i, m}=1 \textup{\,and\,} \psi_{i, m} \in\{0,1\}, \forall m \in \mathcal{M}_i
\end{aligned}
\end{equation}
where $K_i^{\text{min}}$ and $K_i^{\text{max}}$ are the minimum and maximum speculative decoding lengths in tokens considered for edge device $i$. We can find that the Problem \texttt{P1} is an integer programming problem. The optimal solution to \texttt{P1} can be obtained by evaluating each candidate $m\in\mathcal{M}_i$ and selecting $\psi_{i,m^*}=1$ where $m^*=\arg \max _m \sum\nolimits_{K} \mathbb{E}\left[R_i(m,K)\right]$, with all other $\psi_{i,m}=0$. However, a key challenge remains in how to accurately capture the QA query patterns (e.g., the varying complexity and semantic characteristics of user queries) on edge device $i$ and estimating the speculative decoding acceptance behavior $\mathbb{E}[\alpha_{i,m}]$ under different candidate edge draft LLMs $m\in\mathcal{M}_i$. Since the objective of \texttt{P1} is maximizing the expected effective LLM inference throughput $\sum\nolimits_{K} \mathbb{E}\left[R_i(m,K)\right]$, which is governed by the expected speculative decoding acceptance behavior $\mathbb{E}[\alpha_{i,m}]$ on edge device $i$, an inaccurate estimation of $\mathbb{E}[\alpha_{i,m}]$ can lead to suboptimal selection of the edge draft model $m^*$. The estimation method is detailed next.

\subsubsection{Speculative decoding acceptance estimation}\label{subsubsec:speculative_decoding_acceptance_estimation} Intuitively, the speculative decoding acceptance probability $\alpha_{i,m}$ depends on two key factors:
\begin{itemize}[leftmargin=*]
\item \textit{The choice of draft LLM $m$ for edge deployment.} The selected draft model $m$ determines the capability gap between the edge draft LLM and the cloud target LLM. A more capable draft model $m\in\mathcal{M}_i$ (typically larger) tends to generate candidate tokens that align with the target model's outputs, resulting in a higher acceptance probability $\alpha_{i,m}$.
\item \textit{The characteristics of the user query $u_i$.} Simpler user queries tend to yield higher acceptance probabilities $\alpha_{i,m}$, while more complex queries make edge-generated candidate tokens less likely to pass verification by cloud target LLM, imposing greater demands on the draft model's capability.
\end{itemize}

Based on these insights, we propose a lightweight speculative decoding acceptance predictor $z(u_i, m)$ that estimates $\alpha_{i,m}, \forall m \in \mathcal{M}_i$, for each incoming user query $u_i$. The predictor is implemented using a lightweight transformer-based encoder (e.g., DeBERTa-v3~\cite{He2023DeBERTaV3} or ModernBERT~\cite{Warner2025Smarter}) with a regression head on top.

The predictor is trained offline on a curated dataset of historical user queries, where each query $u_i$ is paired with empirically measured acceptance probabilities $\alpha_{i,m}$ across multiple candidate draft LLMs $m$. Once trained, $z(u_i, m)$ is deployed on each edge device $i$. To capture device-specific query patterns, we average the predicted $z(u_i, m)$ over a set of recent local queries to estimate $\mathbb{E}[\alpha_{i,m}]$, which is then substituted into the objective of \texttt{P1} to determine the optimal edge draft LLM deployment $m^*$.

\subsection{Edge Speculative Decoding Adaptation}\label{subsec:edge_speculative_decoding_adaptation}
\subsubsection{Motivation} Multiple edge devices simultaneously process user queries using their locally deployed draft LLMs. During each speculative decoding round, each edge device generates candidate token sequences, which are offloaded to the cloud target LLM and queued for verification. The speculative decoding length $K$ selected by each edge device $i$ determines the amount of verification workload injected into the shared cloud queue per round:
\begin{itemize}[leftmargin=*]
\item Increasing $K$ leads to more candidate tokens being submitted per round, which can exacerbate queuing delay and increase the computational overhead of verification at the cloud.
\item Decreasing $K$ reduces the instantaneous queuing workload, enabling faster verification feedback, but limits the achievable inference progress per speculative decoding round.
\end{itemize}
Consequently, adapting $K$ at each edge device $i$ is essential to regulate its contribution to cloud-side congestion and to balance verification delay against potential effective inference progress, thereby optimizing end-to-end speculative decoding efficiency.

\subsubsection{Queue dynamics of speculative edge-cloud decoding} As illustrated in Fig. \ref{fig:system_model} (lower), let $Q_i(t)$ denote the number of pending speculative decoding tasks (i.e., user queries) at edge device $i$ at the beginning of timeslot $t$. This queue includes both newly submitted user queries and tasks that re-enter the local edge after cloud verification for next-round speculative decoding. During each timeslot $t$, new tasks arrive according to a stochastic process $A_i(t)$. For each task, the edge device $i$ generates a batch of $K_{i}$ candidate tokens before sending them to the cloud for verification. Given that the edge device $i$ generates candidate tokens at a rate $\mu_{i,m^*}$, the effective task service rate is $\mu_{i,m^*}/K_{i}$. In timeslot $t$, the local task queue of edge device $i$ evolves as:
\begin{equation}
\textstyle Q_i(t+1)\!=\!\max\left\{Q_i(t)\!-\!\tau\!\cdot\!\frac{\mu_{i,m^*}}{K_{i}},\,0\right\}+A_i(t),\;\; \forall i\in\mathcal{E}\textup{,}
\end{equation}
where $K_{i}$ denotes the speculative length adapted by edge device $i$ during the latest timeslot $t$. Meanwhile, let $D_i(t)$ denote the number of speculative decoding tasks completed (i.e., edge candidate tokens generated and sent for cloud verification) by edge device $i$ during timeslot $t$ and is given by:
\begin{equation}
\textstyle D_i(t)=\min\left\{Q_i(t),\;\tau\cdot\frac{\mu_{i,m^*}}{K_{i}}\right\}.
\end{equation}

\noindent Similarly, let $Q_c(t)$ denote the number of pending verification tokens at the shared cloud server at the beginning of timeslot $t$. This queue represents tokens generated by all edge devices that have been sent for verification but not yet processed by the cloud target LLM. The aggregated candidate token arrival to the cloud queue is given by:
\begin{equation}
\textstyle A_c(t)=\sum\nolimits_{i\in\mathcal{E}} K_{i}\cdot D_i(t)\textup{,}
\end{equation}
and the cloud queue evolves as
\begin{equation}
\textstyle Q_c(t+1)=\max\left\{Q_c(t)-\tau\cdot\mu_c,\,0\right\}+A_c(t).
\end{equation}

\subsubsection{Workload-aware speculative decoding adaptation} The objective of ELIAS is to maximize effective inference throughput,
defined as the long-term average rate at which verified tokens are
appended to the QA context, i.e., accepted edge-generated candidate
tokens together with the corrected tokens emitted by the cloud target
LLM. To this end, we formulate the runtime adaptation of edge speculative decoding as the following stochastic optimization problem:
\begin{equation}\nonumber
\begin{aligned}
\textstyle \texttt{(P2):} & \max\limits_{K_{i},\forall i, \forall t} \quad\lim\limits_{T\rightarrow\infty} \frac{1}{T} \sum\limits_{t=1}^T \mathbb{E}\left[\sum\limits_{i=1}^E \frac{G_i(m_i^*,K_{i})}{\Gamma_i^\textup{RTT}(m_i^*,K_{i})}\right] \\
& \textstyle \text{s.t.} \; \ C1: \lim_{T \to \infty} \frac{1}{T} \sum_{t=1}^T \mathbb{E}[Q_i(t)] < \infty, \forall i \in \mathcal{E},\\
& \textstyle \quad\;\;\;\, C2: \lim_{T \to \infty} \frac{1}{T} \sum_{t=1}^T \mathbb{E}[Q_c(t)] < \infty,\\
& \textstyle \quad\;\;\;\, C3: K_{i}\in\left\{K_i^{\textup{min}},\cdots, K_{i}^{\textup{max}}\right\}, \forall i, \forall t.
\end{aligned}
\end{equation}
Here, $m_i^*$ denotes the optimal solution of the edge draft LLM deployment derived from Problem \texttt{P1} in Sec. \ref{subsec:edge_draft_llm_deployment}. Constraints \textit{C1} and \textit{C2} ensure the mean-rate stability of the edge task queues $Q_i(t)$ and the shared cloud queue $Q_c(t)$, respectively \cite{Neely2010StochasticNetworkOptimization}.

A key distinction from Problem \texttt{P1} lies in the round-trip time model. The term $\Gamma_i^{\textup{RTT}}$ captures the \textit{online} round-trip latency per speculative edge-cloud decoding round, encompassing draft-model inference at the edge, target-model verification in the cloud, network communications, and queuing delays on both sides. In contrast, $\Gamma_i^{\textup{tot}}$ in Problem \texttt{P1} provides a \textit{static} round-trip estimate that excludes queuing effects. Problem \texttt{P2} refines runtime decision-making by adaptively adjusting the speculative length $K_{i}$, in response to instantaneous workload and queue dynamics, building upon the edge draft LLM deployment foundation established in Problem \texttt{P1}.

Edge-cloud system fluctuates dynamically on short timescales but can be regarded as stable in the long term. Leveraging this property, we apply Lyapunov optimization \cite{Huang2021Enabling}\cite{Perazzone2025Communication} to transform Problem \texttt{P2} into a deterministic optimization problem solved independently within each timeslot, eliminating the need for prior knowledge of system runtime information or the local user query arrival distribution. Let $\Theta(t)=\left[\left\{Q_i(t)\right\}_{i=1}^E, Q_c(t)\right]$ denote the queue backlog vector. To formulate the problem within the Lyapunov optimization framework, we define the quadratic Lyapunov function as:
\begin{equation}\textstyle
    \mathcal{L}(\Theta(t))=\frac{1}{2} \left[Q_c^2(t)+\sum\nolimits_{i\in\mathcal{E}}Q_i^2(t)\right],
\end{equation}
and the corresponding conditional Lyapunov drift as:
\begin{equation}\textstyle
    \Delta(\Theta(t)) = \mathbb{E}\!\left[\mathcal{L}(\Theta(t+1))-\mathcal{L}(\Theta(t)) \mid \Theta(t)\right].
\end{equation}

The underlying principle of our workload-aware speculative adaptation control policy is to maximize, in each time slot, a lower bound on the following reward-minus-drift expression:
\begin{equation}
\label{eq:reward_minus_drift}
V \cdot \mathbb{E}\!\left[R(t) \,\middle|\, \boldsymbol{\Theta}(t)\right] \;-\; \Delta(\boldsymbol{\Theta}(t)),
\end{equation}
where $\Delta(\boldsymbol{\Theta}(t))$ denotes the conditional Lyapunov drift, $R(t) = \sum_{i \in \mathcal{E}} \frac{G_i(m_i^*,K_{i})}{\Gamma_i^\textup{RTT}(m_i^*,K_{i})}$ represents the aggregated effective LLM inference throughput across all edge nodes, and $V \geq 0$ is a tunable control parameter that governs the trade-off between queue stability and reward maximization~\cite{Neely2010StochasticNetworkOptimization}.

\begin{lemma}
According to Lyapunov optimization theory \cite{Neely2010StochasticNetworkOptimization}, under any feasible control optimization algorithm, the reward-minus-drift expression satisfies:
\begin{multline}\label{eq:lemma_3_1}
\textstyle\hspace{-2ex}(\ref{eq:reward_minus_drift}) \geq V \cdot \mathbb{E}\!\left[R(t)\mid \Theta(t)\right]
- \sum_{i\in\mathcal{E}} Q_i(t)\,\mathbb{E}\!\left[A_i(t)-D_i(t)\mid \Theta(t)\right] \\
\textstyle - Q_c(t)\,\mathbb{E} [\sum_{i\in\mathcal{E}} K_{i}D_i(t)-\tau\cdot\mu_c \mid \Theta(t)] - B,
\end{multline}
where $B$ is a positive constant \cite{Neely2010StochasticNetworkOptimization}.
\end{lemma}
\begin{proof}
See Appendix A.
\vspace{-0.5em}
\end{proof}

According to \textsc{Lemma} 3.1, to maximize $R(t)$ and the stability of edge/cloud queues (i.e., $Q_i(t)$ and $Q_c(t)$),  we need to maximize the lower bound of the reward-minus-drift function in each time slot $t$ as expressed in Eq. (\ref{eq:lemma_3_1}). Since $B$ is a constant, the Problem \texttt{P2} can be converted into:
\begin{equation}\nonumber
\begin{aligned}
\textstyle \texttt{(P2'):} \;\; & \max_{K_{i},\forall i, \forall t} \;\; V \cdot R(t) - \sum_{i=1}^E Q_i(t)\bigl(A_i(t)-D_i(t)\bigr) \\
& \textstyle \qquad\qquad\quad - Q_c(t)\Bigl(\sum_{i\in\mathcal{E}} K_{i}D_i(t)-\tau\cdot\mu_c\Bigr) \\
& \textstyle \text{s.t.} \;\; K_{i}\in\{K_i^{\textup{min}},\cdots, K_{i}^{\textup{max}}\}, \;\; \forall i, \forall t.
\end{aligned}
\end{equation}

\subsubsection{Decentralized Optimization for \texttt{P2'}}
A key structural property of Problem \texttt{P2'} is that its objective is \emph{separable} across edge devices once the instantaneous queue backlogs $\{Q_i(t)\}_{i\in\mathcal{E}}$ and the shared cloud queue $Q_c(t)$ are observed. This allows \texttt{P2'} to be decomposed into per-edge subproblem across the $E$ connected edge devices, enabling each edge device to adapt its speculative decoding length \textit{locally} and \textit{asynchronously}, without requiring explicit inter-edge coordination.

\textbf{Per-edge per-round decision rule.} While the analysis assumes a slotted-time model for tractability, the deployed edge-side controller is event-triggered. Each edge device $i$ triggers a decision \textit{at the beginning of every speculative decoding round}, driven by the completion of its previous speculative edge-cloud decoding round. At round $r_{i}$, edge device $i$ observes its local queue backlog $Q_i$ and reads the shared cloud queue $Q_c$, and then selects the speculative length by solving the following local subproblem:
\begin{equation}
\label{eq:per_edge_subproblem}
\begin{aligned}
\textstyle K_{i}^* = \mathop{\arg\max}\limits_{K_i^{\min}\le K_{i}\le K_i^{\max}}
&\textstyle\quad V\cdot\frac{\hat G_i(m_i^*,K_{i})}{\hat\Gamma_i^{\textup{RTT}}(m_i^*,K_{i})}
+ Q_i(t)\,D_i(t) \\ & \quad - Q_c(t)\,K_{i}\,D_i(t),
\end{aligned}
\end{equation}
where $t$ denotes the timeslot in which round $r_i$ of edge device $i$
begins, and the resulting $K_i^*$ is held fixed until the round
completes, spanning at most $W$ timeslots (cf. \textsc{Theorem}~\ref{thm:lyapunov_bound}). $\hat{\Gamma}_i^{\textup{RTT}}(m_i^*, K_{i})$ denotes an online \emph{exponential moving average} estimate of the per-round round-trip latency, maintained separately for each speculative length $K_{i}$. Upon completion of each speculative decoding round with draft length $K_{i}$, edge device $i$ measures the wall-clock round-trip latency $\Gamma_i^{\textup{obs}}(K_{i})$ elapsed from candidate tokens submission to cloud verification result receipt and updates the estimate as:
\begin{equation}
\label{eq:rtt_ema}
\textstyle \hat{\Gamma}_i^{\textup{RTT}}(m_i^*, K_{i}) \leftarrow (1-\eta_n)\cdot \hat{\Gamma}_i^{\textup{RTT}}(m_i^*, K_{i}) + \eta_n \cdot \Gamma_i^{\textup{obs}}(K_{i}),
\end{equation}
where $\eta_n = \max \bigl(\eta_{\min},\, 1/(n+1)\bigr)$ is an adaptive learning rate and $n$ denotes the number of prior observations accumulated for the corresponding $K_{i}$. The estimate is bootstrapped from the static round-trip time model $\Gamma_i^{\textup{tot}}$ derived in Problem~\texttt{P1} before any observations are available. Similarly, the effective LLM inference progress term $\hat{G}_i(m_i^*, K_{i})$  maintains an online \emph{exponential moving average} estimate as follows:
\begin{equation}
\label{eq:gain_ema}
\hat{G}_i(m_i^*, K_{i}) \leftarrow (1-\eta_n)\cdot \hat{G}_i(m_i^*, K_{i}) + \eta_n \cdot G_i^{\textup{obs}}(K_{i}).
\end{equation}
\noindent where $G_i^{\textup{obs}}(K_{i})$ is the number of tokens appended to the QA context in the completed round, i.e., the accepted edge-generated tokens together with the corrected token when a rejection occurs. Intuitively, a larger $Q_c(t)$ discourages aggressive speculative decoding, as longer decoding lengths may exacerbate cloud congestion, whereas a larger local backlog $Q_i(t)$ encourages higher-throughput configurations (i.e., longer speculative decoding lengths) to drain pending user queries. The tunable parameter $V$ controls how closely the proposed policy approaches the optimum of Problem~\texttt{P2}: a larger $V$ yields a smaller optimality gap while maintaining queue stability, as formalized below.

\begin{theorem}[Performance Bound of Decentralized \texttt{P2'}]
\label{thm:lyapunov_bound}
Let $W\!\!=\!\!\lceil\Gamma^{\max}/\tau\rceil$ bound the number of timeslots
spanned by any speculative decoding round, where $\Gamma^{\max}$
denotes a uniform upper bound on the per-round round-trip latency. For
each edge device $i$, we define the effective LLM inference
throughput-estimation error at timeslot $t$ as
\begin{equation}
\label{eq:throughput_estimation_error}
\textstyle \epsilon_i(t)
=
\max_{K_i\in\mathcal{K}_i}
\left|
\frac{\hat G_i(m_i^*,K_i)}
     {\hat\Gamma_i^{\textup{RTT}}(m_i^*,K_i)}
-
\frac{G_i(m_i^*,K_i)}
     {\Gamma_i^{\textup{RTT}}(m_i^*,K_i)}
\right|.
\end{equation}
Assume that the aggregate long-term estimation error is bounded, i.e.,
\begin{equation}
\label{eq:aggregate_estimation_error}
\textstyle \bar{\epsilon}_{\mathrm{est}}
=
\limsup_{T\to\infty}
\frac{1}{T}
\sum_{t=1}^{T}
\mathbb{E}\!\left[
\sum_{i\in\mathcal{E}}\epsilon_i(t)
\right]
<\infty.
\end{equation}
Under the proposed decentralized control policy, each edge device
solves Eq.~(\ref{eq:per_edge_subproblem}) at the beginning of each
speculative decoding round and holds the resulting decision $K_i$
fixed until the round is completed. The resulting time-averaged
effective LLM inference throughput satisfies
\begin{equation}
\label{eq:perf_bound}
\textstyle
\liminf_{T\to\infty}
\frac{1}{T}
\sum_{t=1}^{T}
\mathbb{E}\!\left[R(t)\right]
\geq
R^{\textup{opt}}
-\frac{B_{\mathrm{w}}}{V}
-2\,\bar{\epsilon}_{\mathrm{est}},
\end{equation}
where
$R(t)\!=\!\sum_{i\in\mathcal{E}}
G_i(m_i^*,K_i)/\Gamma_i^{\textup{RTT}}(m_i^*,K_i)$
is the aggregated effective inference throughput achieved by the
proposed control policy at timeslot $t$,
$R^{\textup{opt}}$ denotes the optimal time-averaged objective value
of Problem~\texttt{P2}, and $B_{\mathrm{w}}=\mathcal{O}(W)\cdot B$. 
\vspace{-0.5em}
\end{theorem}
\begin{proof}
See Appendix B.
\vspace{-0.5em}
\end{proof}

\begin{algorithm}[t]
\DontPrintSemicolon
\SetKwInOut{Input}{Input}\SetKwInOut{Output}{Output}
\SetKwFor{ParFor}{for}{in parallel do}{end}

\Input{Edge devices $\mathcal{E}$; deployed draft LLMs $\{m_i^*\}_{i\in\mathcal{E}}$.}
\Output{Adapted speculative lengths $K_{i}^{*}$ at runtime.}

\small{\texttt{/* Per-edge Asynchronous Runtime Adaptation */}}\;
\ParFor{each edge device $i\in\mathcal{E}$}{
  \While{system is running}{
    Wait for next speculative decoding round $r_{i}$ to begin;\;
    Observe local queue $Q_i(t)$ and shared cloud queue $Q_c(t)$;\;
    \BlankLine
    \small{/* Step 1: Select optimal speculative length */}\;
    \For{each candidate $K\in[K_i^{\min}, K_i^{\max}]$}{
      $D_i(t,K) \gets \min\{Q_i(t),\,\tau\cdot\mu_{i,m^*}/K\}$;\;
      $\text{Score}(K) \gets$ Eq.(\ref{eq:per_edge_subproblem});\;
    }
    $K_{i}^{*} \gets \arg\max_{K}\;\text{Score}(K);$\;
    \BlankLine
    \small{/*\! Step 2: Execute speculative edge-cloud decoding \!*/}\;
    Generate $K_{i}^{*}$ candidate tokens using $m_i^*$;\;
    Send candidate tokens to cloud for batch verification;\;
    Receive verified tokens from the cloud target LLM;\;
    \BlankLine
    \small{/* Step 3: Update online estimates */}\;
    Observe $\Gamma_i^{\textup{obs}}(K_{i}^{*})$ and $G_i^{\textup{obs}}(K_{i}^{*})$;\;
    Update $\hat\Gamma_i^{\textup{RTT}}(m_i^*,K_{i}^{*})$ via Eq.~\eqref{eq:rtt_ema};\;
    Update $\hat G_i(m_i^*,K_{i}^{*})$ via Eq.~\eqref{eq:gain_ema};\;
    \BlankLine
    \If{$\langle\textup{eos}\rangle$ not yet generated (QA response not finished)}{re-enqueue task into $Q_i$;}
  }
}
\caption{Distributed Workload-Aware Speculative Decoding Length Adaptation}
\label{alg:decentralized_p2}
\end{algorithm}

The procedure shown in \textsc{Algorithm}~\ref{alg:decentralized_p2} is fully decentralized, requires no prior knowledge of user query arrival distributions, and adapts online to time-varying edge-cloud workloads.

\begin{figure*}[t]
    \centering
    \includegraphics[width=\textwidth]{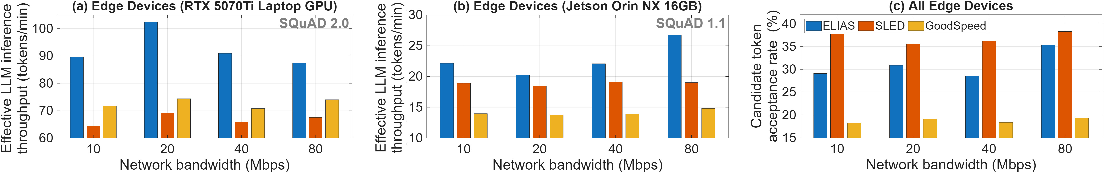}
    \vspace{-2em}
    \caption{Impact of network bandwidth on collaborative edge-cloud speculative decoding.}
    \label{fig:experiment_network_bandwidth}
    \vspace{-0.25em}
\end{figure*}

\begin{figure*}[t]
    \centering
    \includegraphics[width=\textwidth]{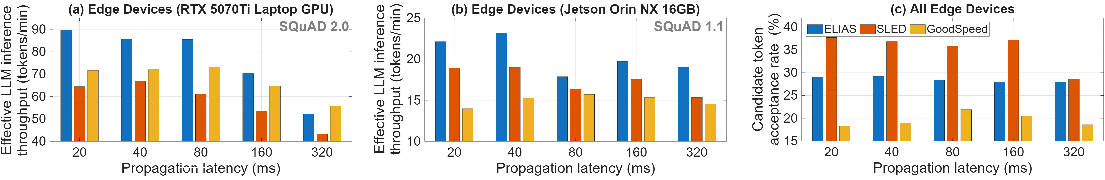}
    \vspace{-2.25em}
    \caption{Impact of network propagation delay on collaborative edge-cloud speculative decoding.}
    \label{fig:experiment_network_propagation}\vspace{-1.25em}
\end{figure*}

\section{Performance Evaluation}
\subsection{Experimental Setup}
We simulate a collaborative edge-cloud speculative decoding testbed to evaluate the performance of ELIAS. Our system comprises two components:
\begin{itemize}[leftmargin=17pt]
\item[(1)] Heterogeneous edge devices comprising two simulated RTX 5070 Ti laptop GPUs and two simulated NVIDIA Jetson Orin NX 16GB devices. Each of these run on a 24GB MIG instance of an NVIDIA RTX PRO 6000 Blackwell Max-Q Workstation Edition GPU, with performance throttling applied to match each device’s compute throughput, and memory capacity/bandwidth characteristics.
\item[(2)] A shared, cloud-based target LLM server running on a NVIDIA RTX PRO 6000 Blackwell Max-Q Workstation Edition GPU with 96GB GPU memory at native performance.
\end{itemize}
Each edge device transmits pending verification tokens to and receives verified tokens from the cloud server through a simulated wireless channel with configurable network bandwidth $B_i$ (10Mbps--80Mbps) and propagation delay $L_i$ (20ms--320ms) parameters \cite{Huang2021Enabling}\cite{Li2025Dynamic}. The LLM inference workload consists of prompt-based question answering using the SQuAD 1.1~\cite{Rajpurkar2016SQuAD} and SQuAD 2.0 datasets~\cite{Rajpurka2018Know}. The higher-capacity RTX 5070 Ti laptop GPU devices handle SQuAD 2.0 (more challenging) tasks, while the resource-constrained Jetson Orin NX 16GB devices handle SQuAD 1.1 (easier) tasks.

The shared cloud server employs Qwen2.5-32B-Instruct~\cite{Qwen2_5} to batch-verify pending tokens submitted by edge devices. Each edge device selects its optimal draft LLM deployment from a set of candidate on-device models: Qwen2.5-1.5B-Instruct, Qwen2.5-3B-Instruct, Qwen2.5-7B-Instruct, and Qwen2.5-14B-Instruct. In solving the optimal edge-based draft LLM deployment through \texttt{P1}, we choose DeBERTa-v3 \cite{He2023DeBERTaV3} as the transformer backbone for the lightweight speculative acceptance predictor $\textbf{z}$ (Sec. \ref{subsubsec:speculative_decoding_acceptance_estimation}) and add a regression head on top of it. Before the prediction head, we apply pooling to DeBERTa's final-layer representations, followed by dropout (rate 0.1). The regression head comprises a linear layer, layer normalization, ReLU activation, a second dropout layer (rate 0.1), and a final linear layer, with a sigmoid function producing the output. We compare ELIAS against the following baselines:
\begin{itemize}[leftmargin=*]
\item \texttt{SLED} \cite{Li2025SLED}: Each edge device deploys the largest feasible on-device LLM to maximize draft-token quality and acceptance likelihood. The speculative decoding length is set to maximize the acceptance ratio of the generated token sequence.
\item \texttt{\textsc{GoodSpeed}} \cite{Tran2026GoodSpeed}: A concave utility function of the speculative decoding length (e.g., $\log(K)$) is used to capture effective inference progress under diminishing returns. The optimal decoding length per device is obtained by maximizing this utility, while draft LLM deployment follows the ELIAS approach.
\item \texttt{EdgeShard} \cite{Zhang2025EdgeShard}:The full target LLM is partitioned across edge and cloud. The optimal partition point is determined to minimize end-to-end collaborative inference latency.
\end{itemize}

\subsection{Experimental Results}

\textbf{Test Case 1 (Overall system performance):}
Figs.~\ref{fig:experiment_network_bandwidth} and \ref{fig:experiment_network_propagation} evaluate effective LLM inference throughput under varying bandwidth ($B_i\in[10,80]$ Mbps) and propagation delay ($L_i\in[20,320]$ ms), respectively. ELIAS consistently outperforms \texttt{SLED} and \texttt{\textsc{GoodSpeed}} across heterogeneous edge devices and QA tasks. Its advantage is particularly pronounced under poor network conditions, i.e., $B_i\leq20$ Mbps or $L_i\geq100$ ms, demonstrating the effectiveness of its online adaptation to real-time edge--cloud network conditions (Sec.~\ref{subsec:edge_speculative_decoding_adaptation}).

\begin{figure*}[t]
    \centering
    \includegraphics[width=\textwidth]{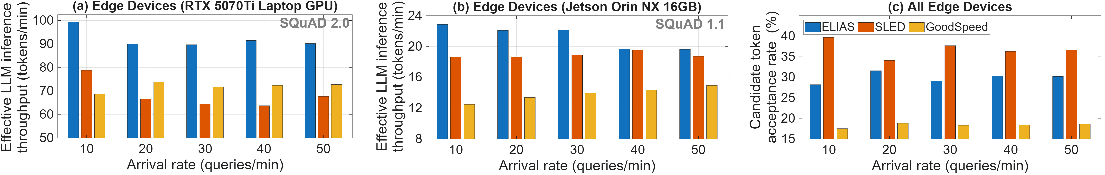}
    \vspace{-1.8em}
    \caption{Impact of user query arrival rate on collaborative edge-cloud speculative decoding.}
    \label{fig:experiment_arrival_rate}
    \vspace{-0.5em}
\end{figure*}

\textbf{Test Case 2 (System stability):}
Fig.~\ref{fig:experiment_arrival_rate} evaluates performance under varying query arrival rates. ELIAS achieves the highest and most stable effective inference throughput on both the RTX 5070 Ti Laptop GPU and Jetson Orin NX 16GB. Although \texttt{SLED} achieves the highest candidate-token acceptance rate, its large on-device draft model slows candidate generation and increases each edge-cloud decoding round. Consequently, higher acceptance does not translate into higher effective throughput. \texttt{\textsc{GoodSpeed}} performs suboptimally because its coarse approximation of diminishing returns yields inaccurate speculative decoding lengths.

\begin{figure}[t]
    \centering
    \includegraphics[width=0.75\columnwidth]{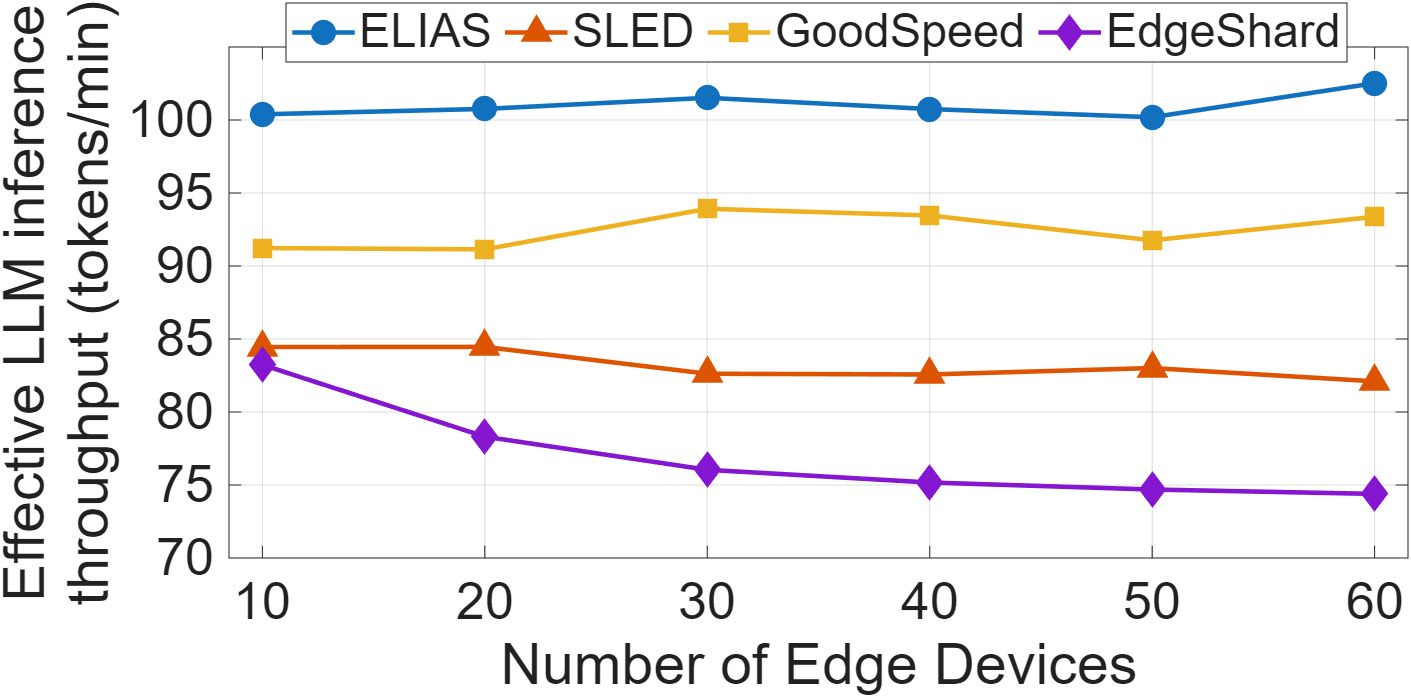}
    \vspace{-0.5em}
    \caption{Impact of the number of edge devices on the collaborative edge-cloud speculative decoding throughput.}
    \label{fig:scalability_experiments}
    \vspace{-1.25em}
\end{figure}

\textbf{Test Case 3 (Number of edge devices):}
Fig.~\ref{fig:scalability_experiments} evaluates scalability as the number of edge devices increases from 10 to 60. ELIAS maintains approximately 100 tokens/min with minimal degradation because its workload-aware adaptation regulates traffic entering the shared cloud verification queue. In contrast, \texttt{EdgeShard} decreases from approximately 85 to 73 tokens/min because its layer-wise partitioning incurs increasing inter-device communication overhead. These results indicate the scalability of ELIAS in multi-edge deployments.

\begin{figure}[t]
    \centering
    \includegraphics[width=0.875\columnwidth]{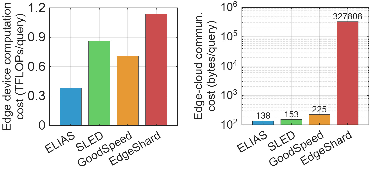}
    \vspace{-1.25em}
    \caption{Comparison of edge device's computation cost (left) and edge-cloud communication cost (right).}
    \label{fig:cost_experiments}
    \vspace{-1em}
\end{figure}

\textbf{Test Case 4 (Computation and communication costs):}
Fig.~\ref{fig:cost_experiments} compares the average computation and communication costs per query. ELIAS achieves the lowest edge computation cost, approximately 0.36 TFLOPs/query, by selecting draft models that balance candidate quality and generation efficiency (Sec.~\ref {subsec:edge_draft_llm_deployment}). Its communication cost is 138 bytes/query, compared with 153 bytes/query for \texttt{SLED} and 225 bytes/query for \texttt{\textsc{GoodSpeed}}. By contrast, \texttt{EdgeShard} requires 327,808 bytes/query to transmit intermediate activations. ELIAS therefore improves effective inference throughput while reducing both computation and communication overhead.

\section{Conclusion}
This paper presents ELIAS, an adaptive optimization framework for speculative decoding in the collaborative edge-cloud continuum. We identify key factors that drive performance degradation in collaborative edge-cloud speculative decoding, focusing on edge draft model deployment and edge speculative decoding length adaptation strategies. To this end, ELIAS combines heterogeneity-aware edge draft LLM selection with workload-aware online adaptation of speculative decoding length. Experimental results show that ELIAS consistently improves effective LLM inference throughput over state-of-the-art baselines while remaining robust under diverse network conditions and workloads. In future work, we will explore the integration of more advanced speculative decoding mechanisms (e.g., tree-based decoding \cite{Xu2025EdgeLLM}) and dynamic runtime draft-model switching to further enhance inference throughput under non-stationary workloads.

\appendices
\section{Proof of Lemma 1}\label{appendix:lemma_3_1_proof}
We derive an upper bound on the conditional Lyapunov drift $\Delta(\Theta(t))$. From the edge queue dynamics Eq. (3) and the cloud queue dynamics Eq. (6), applying the standard inequality $(\max\{a-b,0\}+c)^2 \leq a^2 + b^2 + c^2 - 2a(b-c)$ for non-negative $a, b, c$ to both queues, we obtain:
\begin{equation}\nonumber
\textstyle Q_i^2(t\!+\!1) \leq Q_i^2(t)\!+\!(\tau\mu_i/K_{i})^2\!+\!A_i^2(t)\!-\!2Q_i(t)\bigl(D_i(t)\!-\!A_i(t)\bigr),
\end{equation}
\begin{equation}\nonumber
\textstyle Q_c^2(t\!+\!1)\!\leq\!Q_c^2(t)\!+\!(\tau\mu_c)^2 + A_c^2(t)\!-\!2Q_c(t)\Bigl(\tau\mu_c\!-\! \textstyle\sum\limits_{i\in\mathcal{E}}K_{i}D_i(t)\Bigr),
\end{equation}\nonumber
where $D_i(t) = \min\{Q_i(t),\,\tau\mu_i/K_{i}\}$. Substituting into the Lyapunov drift $\Delta(\Theta(t))=\mathbb{E}[\mathcal{L}(\Theta(t\!+\!1))-\mathcal{L}(\Theta(t))\mid\Theta(t)]$, taking conditional expectations, and grouping constant terms yields:
\begin{equation}\nonumber
\begin{aligned}
\textstyle\Delta(\Theta(t)) &\leq B - \sum_{i\in\mathcal{E}} Q_i(t)\,\mathbb{E}\bigl[D_i(t) - A_i(t)\mid\Theta(t)\bigr] \\
&\textstyle \quad - Q_c(t)\,\mathbb{E}\Bigl[\tau\mu_c - \sum_{i\in\mathcal{E}}K_{i}D_i(t)\,\Big|\,\Theta(t)\Bigr],
\end{aligned}
\end{equation}
where $B = \frac{1}{2}\sum_{i\in\mathcal{E}}\mathbb{E}[(\tau\mu_i/K_{i})^2 + A_i^2(t)] + \frac{1}{2}\mathbb{E}[(\tau\mu_c)^2 + A_c^2(t)]$ is a finite positive constant under bounded arrival and service rates. Subtracting the drift bound from $V~\cdot~\mathbb{E}~[R(t)~\!\mid\!~\Theta(t)]$ directly yields Eq.~(\ref{eq:lemma_3_1}). \qed

\section{Proof of Theorem 1}
\label{appendix:theorem_3_2_proof}

Each round spans at most $W$ timeslots, so each edge device
updates its decision at least once per $W$-timeslot window. Summing the
one-timeslot bound of \textsc{Lemma}~1 over a window, the queue weights
are evaluated at the window start $\Theta(t)$ and thus accommodate
decisions held fixed within a round. By Lyapunov optimization
theory~\cite{Neely2010StochasticNetworkOptimization}, for any
$\delta\!>\!0$ there exists a stationary randomized policy $\pi^*$ with
$\mathbb{E}[R^{\pi^*}(t)]\!\geq\!R^{\textup{opt}}\!-\!\delta$ satisfying
the constraints of \texttt{P2}. Since its decisions are independent of the
queue state, it can re-randomize only at window boundaries without
loss. Our policy maximizes the windowed bound over this class, so
substituting $\pi^*$ yields:
\begin{equation}\nonumber
\begin{aligned}
&\textstyle \Delta_W(\Theta(t))\!-\!
V\cdot\mathbb{E}\!\left[
\sum_{s=0}^{W-1}R(t+s)
\,\middle|\,\Theta(t)
\right] \leq
B'\!-\!
V\cdot W \cdot
\nonumber\\
&\textstyle \qquad (R^{\textup{opt}}-\delta)
+
2\cdot V\cdot \mathbb{E}\!\left[
\sum_{s=0}^{W-1}\sum_{i\in\mathcal E}\epsilon_i(t+s)
\,\middle|\,\Theta(t)
\right],
\end{aligned}
\end{equation}
\noindent where $B'=\mathcal{O}(W^2)\cdot B$ absorbs the bounded queue variation and
the loss caused by asynchronous per-round decisions. Summing the above inequality over consecutive $W$-timeslot windows, telescoping the Lyapunov terms, dividing by $V\cdot T$, and letting
$T\to\infty$ and $\delta\to0$ yield:
\begin{equation}\nonumber
\textstyle \liminf_{T\to\infty}
\frac{1}{T}\sum_{t=1}^{T}\mathbb{E}[R(t)]
\geq
R^{\textup{opt}}
-\frac{B_{\mathrm w}}{V}
-2\bar{\epsilon}_{\mathrm{est}},
\end{equation}
where $B_{\mathrm w}=B'/W=\mathcal{O}(W)B$. This proves
Eq.~(\ref{eq:perf_bound}). \qed

\newcommand{\BIBdecl}{\setlength{\itemsep}{0.12 em}}
\bibliographystyle{IEEEtran}
\bibliography{./manuscript}

\end{document}